\documentclass[letterpaper,10pt,journal,twoside]{IEEEtran}

\usepackage[caption=false,font=normalsize,labelfont=sf,textfont=sf]{subfig}
\usepackage{textcomp}
\usepackage{stfloats}
\usepackage{url}

\usepackage{times}
\usepackage{xcolor}
\usepackage{amsmath,amssymb,bm}
\usepackage{amsthm}
\usepackage{graphicx}
\usepackage{booktabs}
\usepackage[ruled,vlined,linesnumbered,noend]{algorithm2e}
\usepackage{multirow}
\usepackage{mathabx}
\usepackage{array}
\usepackage{cite}
\usepackage[bookmarks=true]{hyperref}

\theoremstyle{definition}
\newtheorem{definition}{Definition}
\newtheorem{remark}{Remark}

\usepackage{balance}
\hypersetup{
  pdftitle={SCOUTS: Multi-rescuee Escorting and Risk Clearance in Unknown Environments under Limited Communication},
  pdfauthor={Yanze Bao, Zhuoli Tian, Meng Guo}
}
\DeclareRobustCommand{\contactemail}[1]{{\hypersetup{hidelinks}\href{mailto:#1}{\texttt{#1}}}}
\begin{document}
\title{\LARGE \bf SCOUTS: Multi-rescuee Escorting and Risk Clearance
  in Unknown Environments under Limited Communication}

\author{Yanze Bao\textsuperscript{1}, Zhuoli Tian\textsuperscript{2}, and Meng Guo\textsuperscript{2}%
\thanks{This work has been submitted to the IEEE for possible publication. Copyright may be transferred without notice, after which this version may no longer be accessible.}%
\thanks{The authors are with \textsuperscript{1}the College of Engineering and \textsuperscript{2}the School of Advanced Manufacturing and Robotics, both at Peking University, \mbox{Beijing 100871, China}.
Corresponding author: \contactemail{meng.guo@pku.edu.cn}.}}

\maketitle

\begin{abstract}
  Multi-robot teams are increasingly deployed in
  missions where multiple rescuees must traverse unknown and
  hazardous spaces, such as reconnaissance, disaster response,
  and subterranean inspection. In these settings,
  exploration is useful only when new information reaches rescuees
  in time to improve safe motion; map coverage alone is therefore an
  insufficient objective. This letter studies the online multi-rescuee
  escorting problem in unknown environments with risk regions and limited
  communication among the robots and rescuees. The proposed framework {SCOUTS}
  jointly plans frontier exploration, intermittent pairwise
  meetings, return events to rescuees, and collaborative risk clearance,
  to reduce the worst arrival time among rescuees. The core idea is to make
  exploration task-oriented by coupling information acquisition with timely
  information delivery and risk removal. Robots revise local plans
  according to the predicted effect of exploration, information delivery,
  and risk clearance on the bottleneck arrival time.
  Meetings trigger joint planning using fused maps and detected risks, return events
  deliver timely guidance to multiple rescuees,
  and clearance reduces the expected task duration.
  Both simulations and hardware experiments validate its performances
  over five baselines.
\end{abstract}

\section{Introduction}\label{sec:intro}

Mobile robot teams are increasingly deployed as scouts in confined, cluttered,
and hazardous environments, including disaster sites
\cite{murphy2004rescue} and subterranean
spaces \cite{petravcek2021large}. Such missions are important because
timely environmental knowledge can directly affect whether rescuees can move
safely through partially observed spaces. This work considers online
multi-rescuee guidance in unknown workspace with risk
regions and limited communication. Robots explore the workspace,
update local maps through SLAM, exchange information,
detect risk regions, perform risk clearance, and provide guidance so that
rescuees can reach their destinations safely and quickly.

This problem is challenging as exploration, communication, guidance, and
clearance are tightly coupled in an online setting. Map expansion is useful
only if newly discovered information can be shared with the relevant robots and
returned to rescuees. Limited
communication prevents the team from maintaining a common global map and
requires planned intermittent coordination
\cite{saboia2022achord,gao2022meeting,song2024rendezvous}. Online risk
discovery further requires each robot to reason with incomplete and asymmetric
knowledge. In addition, collaborative risk clearance is beneficial only when
its effect on
rescuee motion outweighs the induced delay. The planner must therefore balance
information acquisition, communication, rescuee progress, and
collaborative clearance while reducing the arrival time over all
rescuees.

\begin{figure}[t]
  \centering
  \includegraphics[width=0.9\linewidth]{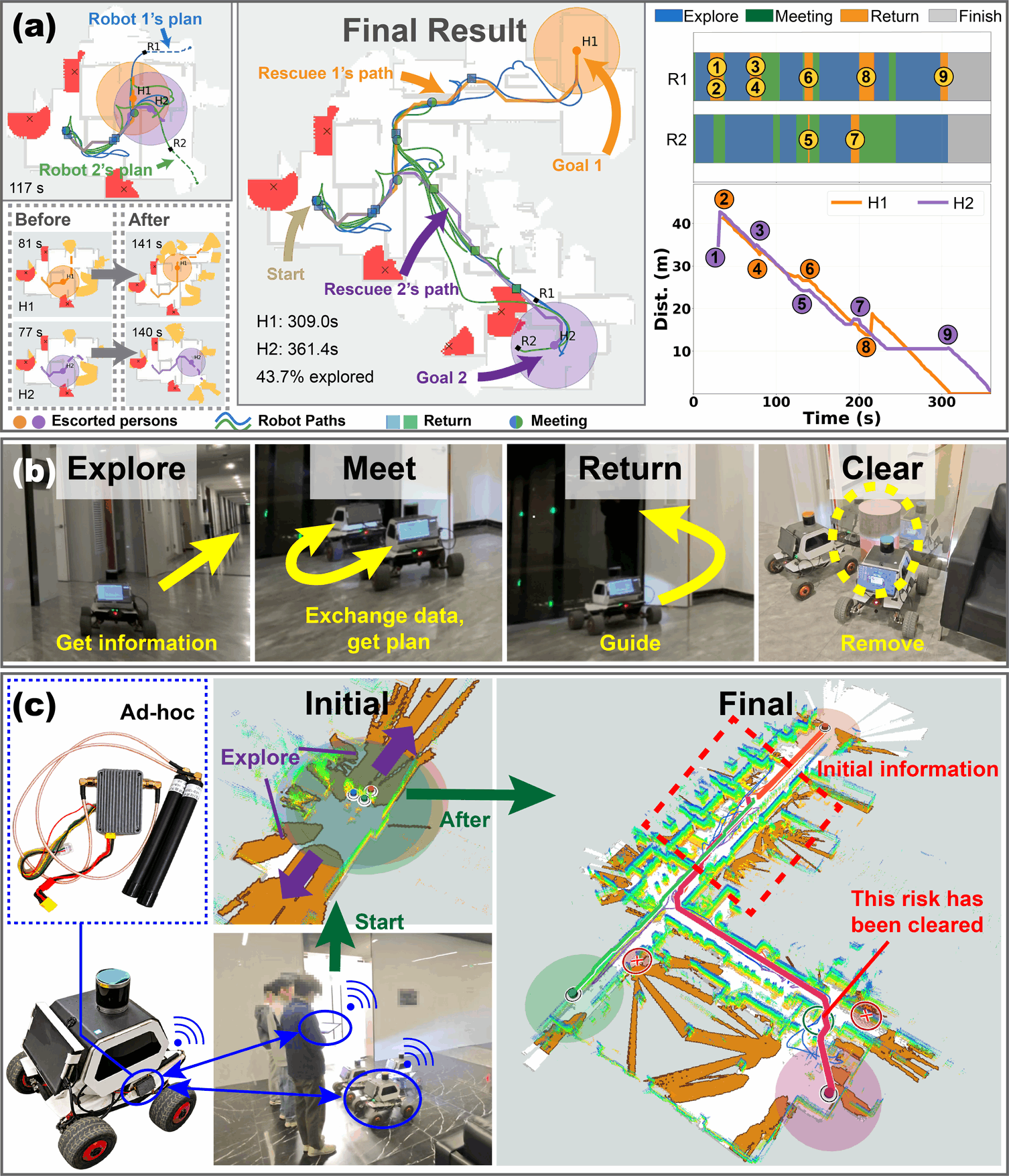}
  \vspace{-0.1in}
  \caption{Illustration of multi-rescuee escorting via \textbf{SCOUTS} in
    unknown environments with risk regions and limited communication.
  \textbf{(a)} Simulation of~$2$ robots escorting~$2$ rescuees in \emph{Office-1}:
  task-driven exploration and map and path updates after return events (\textbf{left}),
  final robot and rescuee trajectories (\textbf{middle}), and robot task schedules and
  estimated remaining guidance-path lengths of rescuees (\textbf{right}).
  \textbf{(b)} Hardware snapshots of exploration, a robot--robot meeting,
  return-service guidance, and collaborative risk clearance.
  \textbf{(c)} Hardware experiment with~$3$ Scout-mini robots and~$3$
  rescuees, equipped with the ad-hoc communication devices (\textbf{left}),
  initial and final point-cloud map with
  guidance trajectories and cleared risks  (\textbf{right}).}
  \label{fig:overall}
  \vspace{-0.2in}
\end{figure}

\subsection{Related Work}\label{subsec:related_work}

\subsubsection{Exploration and Mapping}
Coverage-oriented exploration forms the basis of many autonomous mapping
systems. Frontier-based exploration selects boundaries between known and
unknown space~\cite{yamauchi1997frontier}, and coordinated multi-robot
assignment distributes robots by considering travel cost and expected
information gain~\cite{burgard2005coordinated}. Later decentralized and
large-scale planners improve this pipeline through map sharing, hierarchical
representations, frontier sampling, global map prediction, and space-oriented
coordination~\cite{zhou2023racer,cao2023tare,ho_kim2024mapex,liu2025flare}.
The common objective of these methods is to explore the whole workspace quickly.
In rescuee escorting, the utility of exploration is not
determined by how much area is revealed. A frontier is useful only if the
new information can influence safe rescuee motion, for example by shortening a
future route. Existing exploration objectives therefore do not directly capture
the task-level objective for multi-rescuee guidance.

\subsubsection{Communication-constrained Coordination}
Limited communication is a fundamental constraint in field robot teams,
especially in confined or cluttered workspaces where connectivity is
intermittent. Connectivity-preserving relay chains maintain communication during
motion~\cite{kim2026relay},
while rendezvous planning and intermittent map exchange
allow robots to merge information after operating
separately~\cite{zhang2022mr,saboia2022achord,gao2022meeting,
silva2024communication,song2024rendezvous}. Recent work also considers bandwidth-limited
exploration~\cite{hui2025pcexplorer} and mobile messengers that visit agents
to relay information~\cite{wang2025messenger}. These
approaches demonstrate that exploration and communication should be planned
together, but communication is typically valued through robot-centric metrics
such as connectivity, map consistency, or exploration time.
In multi-rescuee escorting, reports of newly detected risks and newly
mapped routes help robots decide whether to guide a rescuee along a
detour or work together to clear a blocked passage. A delay in sharing
these findings can leave the rescuee waiting at the end of the known
safe path until a robot returns with updated guidance.

\begin{figure*}[!t]
  \centering
  \includegraphics[width=0.85\textwidth]{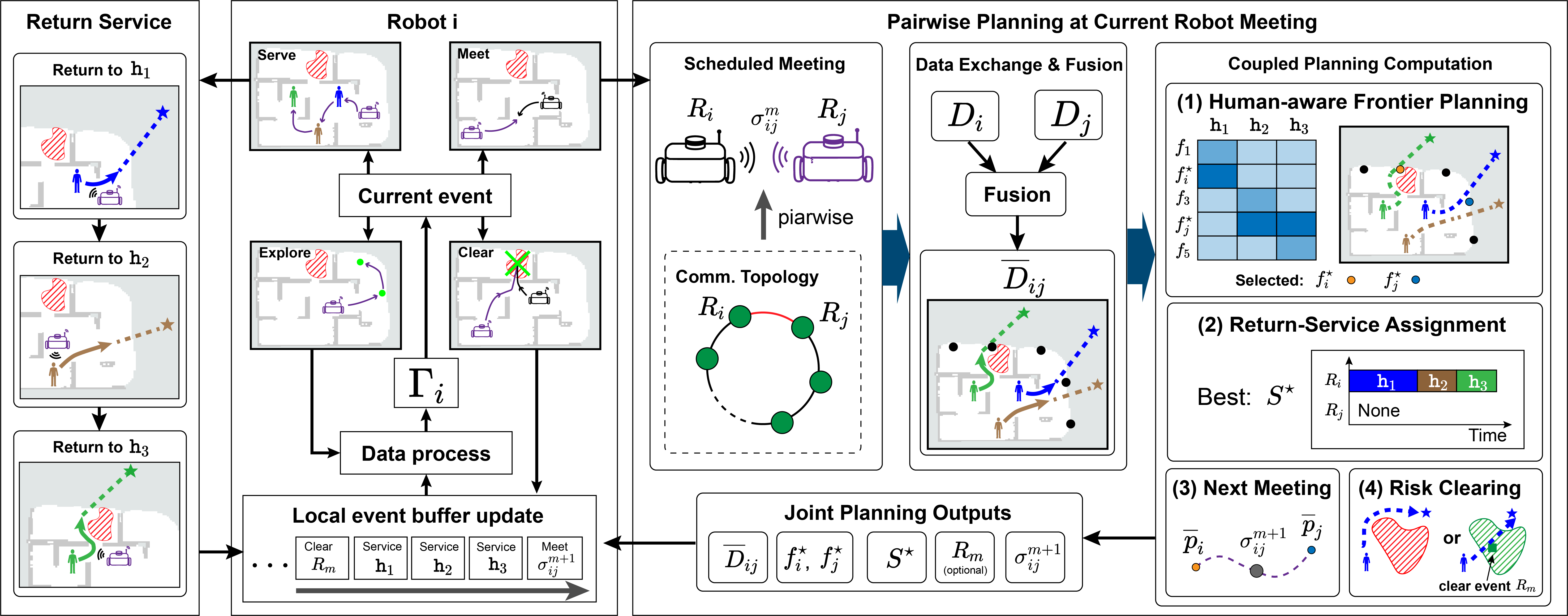}
  \vspace{-0.1in}
\caption{Overview of the proposed event-driven framework.
\textbf{Left}: sequential return-service guidance for rescuees.
\textbf{Middle}: local robot execution, data processing, and event-buffer
updates. \textbf{Right}: information fusion and coupled pairwise planning
at robot meetings, including task-driven frontier selection, return
assignment, next-meeting optimization, and risk clearance.}
  \label{fig:framework}
  \vspace{-0.2in}
\end{figure*}

\subsubsection{Rescuee Guidance and Interaction}
{Robotic assistance in hazardous missions has studied supervision, operator
awareness, trust, interaction workload, and field communication
interfaces~\cite{murphy2004rescue,cai2019inspect}.}
{Recent systems incorporate user requests,
operator updates, and limited-communication assistance into exploration
frameworks~\cite{tian2024ihero}.} Goal-driven
exploration and learning-based navigation instead focus on reaching specified
destinations in unknown environments, while guidance and escort models consider
visibility, intention prediction, and assisted
motion~\cite{2021intention,2023escort}.
The work in~\cite{tian2026bodyguards} couples task-oriented exploration,
intermittent communication, and risk-aware guidance for a single operator.
However, multi-rescuee escorting additionally requires joint return-service allocation
and collaborative risk clearance to reduce the worst arrival time under
incomplete maps and safety constraints.

\subsection{{Our Method}}\label{subsec:scouts_framework}

{The proposed framework \textbf{SCOUTS} is a distributed online framework for
  multi-rescuee escorting under intermittent connectivity, as shown in Fig.~\ref{fig:framework}.}
Each robot maintains
a local map and revises its unexecuted plan suffix. At pairwise meetings,
robots fuse local information and evaluate candidate updates by their predicted
effect on the worst rescuee arrival time. Frontier selection targets
task-relevant information, return events deliver conservative
guidance, and clearance is inserted when its predicted benefit outweighs the
robot effort. This coordination turns online discoveries into actionable guidance.
In simulation, the mean reduction in bottleneck arrival
time is more than~$12.6\%$ relative to any of the five baselines.

The contributions are twofold: (I) \textbf{an online multi-rescuee escorting problem}
with distributed guidance and collaborative risk clearance, formulated over
joint robot and rescuee local plans through a min--max arrival-time objective
under limited communication; (II) \textbf{a distributed
planning framework} that couples task-driven exploration, return-service allocation,
and risk clearance, via only pairwise exchanges.

\section{Problem Description}
\label{sec:problem}

\subsection{Robot Operation in an Unknown Workspace}
\label{sec:problem_robots}

Consider an initially unknown planar workspace
$\mathcal{W}\subset\mathbb{R}^2$ with static obstacles. The robot team is
indexed by $\mathcal{N}\triangleq\{1,\cdots,N\}$. Robot $i\in\mathcal{N}$
has position $\bm{p}_i(t)\in\mathcal{W}$, local map
$\mathcal{M}_i(t)\subset\mathcal{W}$, and maximum speed $v_i>0$.
Each robot can move within the freespace~$\mathcal{W}_{\texttt{free}}\subset \mathcal{W}$
and updates this map via simultaneous localization and mapping (SLAM):
$\mathcal{M}_i(t^+)\triangleq\texttt{SLAM}\bigl(\bm{p}_i(t),\bm{y}_i(t),\mathcal{M}_i(t)\bigr)$,
where $\bm{y}_i(t)$ denotes the sensor data collected by robot $i$ at time $t$.
Since exploration and communication are both local, different robots may hold
different maps at the same time.
Moreover, each robot is equipped with an ad-hoc communication device,
as shown in Fig.~\ref{fig:overall}(c).
Two robots $i,j\in\mathcal{N}$ can exchange data only when:
\begin{equation}
 \begin{aligned}
  &\bigl(D_i(t^+),D_j(t^+)\bigr)
    \triangleq
    \texttt{Com}_{ij}\bigl(D_i(t),D_j(t)\bigr),\\
&\texttt{Qual}\bigl(\bm{p}_i(t),\bm{p}_j(t), \mathcal{W}\bigr)
    \ge \underline{c};
\end{aligned}
\label{eq:comm-cond}
\end{equation}
where $\texttt{Qual}(\cdot)$ measures the communication quality
given their current positions within the workspace;
$\underline{c}>0$ is the admissible threshold;
$D_i,D_j$ are local data at each robot,
including merged map, local plans, and rescuee information.

Lastly, the workspace contains regions that are unsafe and risky
for the rescuees to enter, denoted by~$\overline{\mathcal{R}}\triangleq
\{\mathcal{R}_m\mid m\in\mathcal{M}\}$, where
$\mathcal{M}\triangleq\{1,\cdots,M\}$ is the risk index set. Risk
$m$ has a source location $\bm{z}_m\in\mathcal{W}$ and a radius
$\rho_m>0$, i.e.,
\begin{equation}
    \mathcal{R}_m
    \triangleq
    \left\{
    \bm{p}\in\texttt{LOS}(\bm{z}_m,\mathcal{W})
    \;\middle|\;
    \|\bm{p}-\bm{z}_m\|\le \rho_m
    \right\},
    \label{eq:risk_region}
\end{equation}
where $\texttt{LOS}(\bm{z}_m,\mathcal{W})$ is the portion of the
workspace visible from $\bm{z}_m$.
Each risk region is detected once the risk source is within the sensor range of any robot.
Risk locations are initially unknown; a conservative radius bound
$\bar\rho\ge\max_m\rho_m$ is available for guidance near unexplored regions.
At least $N_m\in\{1,\cdots,N\}$ robots can collaboratively clear risk~$m$
by gathering at~$\mathcal{R}_m$ and performing \emph{the clearance}
action for duration~$\tau_m>0$.
Afterwards, this risk is removed from~$\overline{\mathcal{R}}(t)$.

Consequently, the local plan of robot~$i\in \mathcal{N}$
is a sequence of motion and actions:
$\Gamma_i \triangleq
    \pi_i^0\,\sigma_i^1\,\pi_i^1\,\sigma_i^2\,\pi_i^2\,\cdots$,
where each $\ell$-th
segment contains $\pi_i^\ell$ as a timed path;
and $\sigma^\ell_i$ as a generic action including
the scheduled meeting~$(\texttt{com},j,\bm{p}_i,t_{ij}^\ell)$
with robot~$j$ at location $\bm{p}_i$ and time~$t_{ij}^\ell$
subject to~\eqref{eq:comm-cond},
or the collaborative clearance~$(\texttt{clr},\mathcal{N}_i^{\ell},
\mathcal{R}^\ell_m,t^\ell_m)$
with robots in~$\mathcal{N}_i^{\ell}\subset \mathcal{N}$ for risk
region~$\mathcal{R}^\ell_m\in \overline{\mathcal{R}}$ at time~$t^\ell_m$.

\subsection{Rescuee Motion and Objective}
\label{sec:problem_rescuees}

Moreover, there is a set of $K>0$ rescuees scattered within the workspace,
denoted by $\mathcal{H}\triangleq\{\texttt{h}_k\mid k\in\mathcal{K}\}$,
where $\mathcal{K}\triangleq\{1,\cdots,K\}$.
Each rescuee $\texttt{h}_k$ has position $\bm{p}_{\texttt{h}}^k(t)\in\mathcal{W}$,
local map $\mathcal{M}_{\texttt{h}}^k(t)\subset\mathcal{W}$, maximum speed
$v_h>0$, and destination $\bm{p}_{\texttt{G}}^k\in\mathcal{W}$.
The objective is to escort all rescuees safely to their destinations
by guiding their positions, i.e.,
\begin{equation}
    \bm{p}_{\texttt{h}}^k(t)
    \in \mathcal{W}_{\texttt{free}}
    \setminus
    \bigcup_{\mathcal{R}_m\in\overline{\mathcal{R}}(t)}\mathcal{R}_m,
    \quad \forall k\in\mathcal{K},\ t\ge 0;
    \label{eq:safe_motion_constraint}
\end{equation}
where~$\overline{\mathcal{R}}(t)$ is the set of all uncleared risk regions at
time~$t$, with $\overline{\mathcal{R}}(0)=\overline{\mathcal{R}}$.
However, both the free space and risk regions are initially \emph{unknown}
to all rescuees, which are not equipped with sensors for SLAM.
Thus, it is essential that the rescuees communicate with robots to obtain
this information.
In particular, each rescuee has the same communication device.
The robot--rescuee communication is feasible under the same
condition in~\eqref{eq:comm-cond}, i.e.,
$\texttt{Qual}(
\bm{p}_i(t),\bm{p}_{\texttt{h}}^k(t),\mathcal{W})\ge \underline{c}$
for robot~$i$ and rescuee $\texttt{h}_k$.
Afterwards, the rescuee can update its local map~$\mathcal{M}_{\texttt{h}}^k$
for safe navigation.
The local plan of rescuee~$\texttt{h}_k$ is defined as:
    $\Gamma_{\texttt{h}}^k
    \triangleq
    \pi_{k}^0\,\sigma_{k}^1\,
    \pi_{k}^1\,\sigma_{k}^2\,
    \pi_{k}^2\,\cdots$,
where each segment~$\pi_{k}^\ell$ respects the speed~$v_{\texttt{h}}$ and safety
in~\eqref{eq:safe_motion_constraint};
and $\sigma_{k}^\ell\triangleq (\texttt{com},i,\bm{p}_i(t),t^\ell_{ki})$
is the scheduled contact with robot~$i$ at time~$t^\ell_{ki}$.
Rescuee~$\texttt{h}_k$ reaches~$\bm{p}^k_{\texttt{G}}$ at time~$T_{\texttt{h}}^k>0$.

\subsection{Joint Online Planning Problem}
\label{sec:problem_joint}

The joint plan of all robots and rescuees is denoted
by~$\widehat{\Gamma} \triangleq \bigl(\{\Gamma_i\}_{i\in\mathcal{N}},
\{\Gamma_{\texttt{h}}^k\}_{k\in\mathcal{K}}\bigr)$,
including robot exploration, map exchange, risk clearance, and rescuee
guidance. The mission objective is to minimize the worst rescuee arrival time:
\begin{equation}
  \underset{\widehat{\Gamma}}{\textbf{min}}\;
  \big\{\underset{k\in\mathcal{K}}{\textbf{max}}\; T_{\texttt{h}}^k \big\},
    \label{eq:objective}
\end{equation}
{where the minimization ranges over joint plans~$\widehat{\Gamma}$,
  under the communication and safety constraints above
  in~\eqref{eq:comm-cond}-\eqref{eq:safe_motion_constraint}.}
Note that this problem is intrinsically online as the obstacle map, risk regions,
and future meeting events are not available a priori. Information is
revealed only through local sensing and
robot--robot--rescuee communication.

\begin{remark}
\label{rem:online_escorting_difficulty}
Objective~\eqref{eq:objective} couples exploration, intermittent communication,
guidance, and clearance. Existing methods primarily address coverage
\cite{yamauchi1997frontier,burgard2005coordinated,zhou2023racer,cao2023tare},
communication-aware coordination~\cite{saboia2022achord,gao2022meeting,song2024rendezvous},
or guidance~\cite{2023escort,tian2026bodyguards}, leaving their joint allocation
across multiple rescuees unresolved.
\hfill $\blacksquare$
\end{remark}

\section{Proposed Solution}\label{sec:solution}
This section presents the {SCOUTS} framework,
including the intermittent map and state synchronization
in Sec.~\ref{subsec:coordination_frontier}, return-event planning in
Sec.~\ref{sec:return_event}, risk clearance in
Sec.~\ref{subsec:risk_clearing}, and the integrated online execution in
Sec.~\ref{subsec:online}. These components jointly optimize the local plans
in unknown environments and local communication for objective~\eqref{eq:objective}.
\subsection{Intermittent Coordination and Task-Driven Exploration}
\label{subsec:coordination_frontier}

{An intermittent coordination
scheme~\cite{saboia2022achord,silva2024communication,tian2026bodyguards}
is adopted to exchange local data and maintain robot--robot--rescuee
meetings.} The idea is to combine a jointed wheel
communication with task-driven exploration and rendezvous.

\subsubsection{Jointed Wheel Communication Graph}
\label{subsubsec:ring_based_communication}

\begin{figure}[!t]
  \centering
  \includegraphics[width=0.9\linewidth]{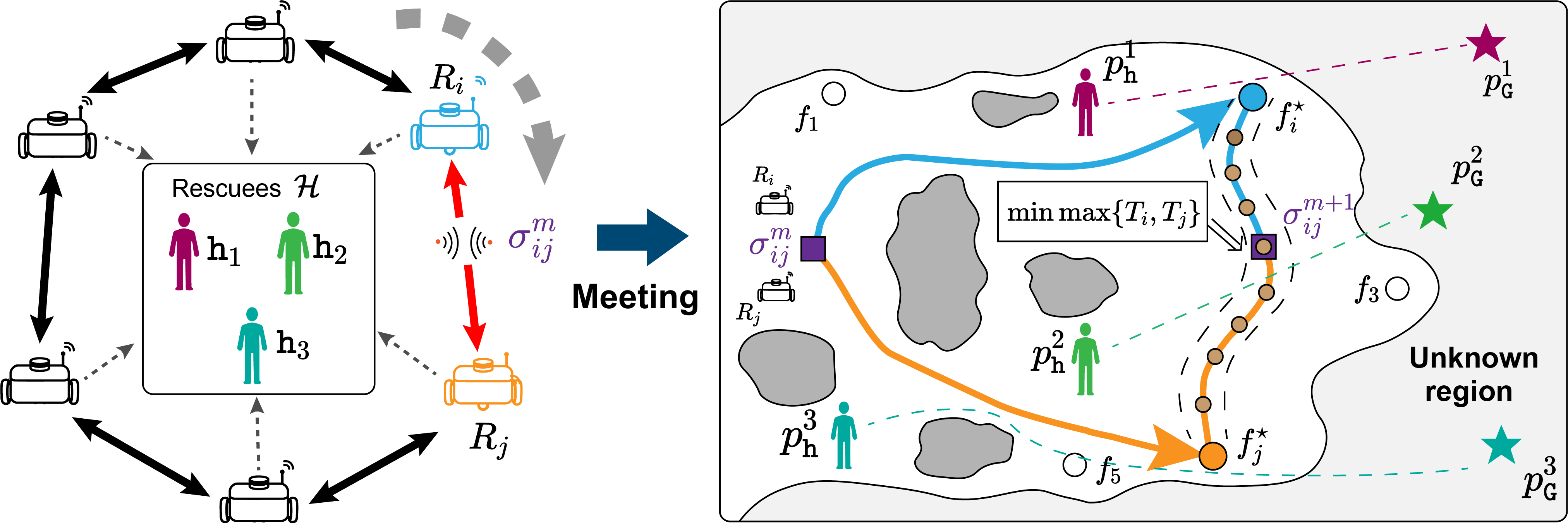}
  \vspace{-0.1in}
  \caption{Intermittent pairwise coordination under the jointed wheel
    communication graph~$\mathcal{G}_{\texttt{jw}}$,
    where the robot--robot meetings~$\{\sigma_{ij}\}$ propagate updated maps
    and local plans, and robot--rescuee returns update guidance plans~$\{\Gamma^k_{\texttt{h}}\}$.}
  \vspace{-0.1in}
  \label{fig:intermittent_comm}
\end{figure}

Robot–robot and robot–rescuee pairs may communicate whenever~\eqref{eq:comm-cond} holds. Only scheduled meetings and returns on the graph in
Fig.~\ref{fig:intermittent_comm} trigger joint planning and guidance
updates, respectively.

\begin{definition}
\label{def:jointed_wheel_graph}
Given the robot set $\mathcal{N}$ and the rescuee set $\mathcal{H}$, the
\emph{jointed wheel} graph is the undirected graph
$\mathcal{G}_{\texttt{jw}}\triangleq\bigl(\mathcal{V},\, \mathcal{E}_{\texttt{jw}}\bigr),$
where $\mathcal{V}\triangleq\mathcal{N}\cup\mathcal{H}$;
$\mathcal{E}_{\texttt{jw}}\triangleq
\mathcal{E}_{\texttt{rr}}\cup\mathcal{E}_{\texttt{rh}}$;
$\mathcal{E}_{\texttt{rr}}\triangleq
\{(i,i+1)\mid i=1,\cdots,(N-1)\}\cup\{(N,1)\}$ are robot--robot links;
and $\mathcal{E}_{\texttt{rh}}\triangleq
\{(i,\texttt{h}_k)\mid i\in\mathcal{N},\,k\in\mathcal{K}\}$ are robot--rescuee links.
\hfill $\blacksquare$
\end{definition}

Note that the graph~$\mathcal{G}_{\texttt{jw}}$ above is a communication template for event execution
rather than a persistent network: only the edge associated with the executed robot--robot
scheduled meeting or robot--rescuee return is realized at a given time.
{Hence, the wheel is \emph{jointedly formed} over time~\cite{tian2026bodyguards}, which reduces persistent
information exchange and removes the need for all-time
connectivity~\cite{saboia2022achord}.}
For any neighboring robots~$(i,j)\in \mathcal{E}_{\texttt{rr}}$,
the $m$-th confirmed robot--robot meeting event is defined as:
\begin{equation}
    \sigma_{ij}^{m}
    \triangleq
    \bigl(\texttt{com},\,i,\,j,\,\bm{p}_{ij}^{m},\,t_{ij}^{m}\bigr),
    \label{eq:rr_meeting_event}
\end{equation}
where~$\bm{p}_{ij}^{m}\in\mathcal{W}$ and~$t_{ij}^{m}>0$
are the meeting location and time. Note that robot~$j$ computes both plans.

\subsubsection{Frontier Selection by Rescuee-Travel Gain}
\label{subsubsec:task_oriented_frontier}

After a confirmed meeting between neighboring robots $i$ and $j$, the merged
map is constructed as
$\mathcal{M}_{ij}(t)\triangleq
\texttt{Merge}(\mathcal{M}_i(t),\mathcal{M}_j(t))$, following standard
multi-robot map fusion principles
~\cite{tian2022kimera,zhang2022mr}.
Let $\mathcal{F}(\mathcal{M})$ denote the frontiers extracted from map
$\mathcal{M}$ and
$\widehat{\mathcal{H}}\triangleq
\{\texttt{h}_k\in\mathcal{H}\mid
k \in \widehat{\mathcal{K}}\}$, where $\widehat{\mathcal{K}} =
\{k \in \mathcal{K} \mid \bm{p}_{\texttt{h}}^{k}\neq\bm{p}_{\texttt{G}}^{k}\}$,
denote the set of rescuees that have not reached their goals,
then each frontier is evaluated by a task-driven potential gain defined as follows.

\begin{definition}
\label{def:frontier_via_distance}
For rescuee $\texttt{h}_k$ and frontier
$f\in\mathcal{F}(\mathcal{M})$, the estimated \emph{via-distance} through $f$ is given by:
$
    \chi_k(f,\mathcal{M})
    \triangleq
    d\bigl(\bm{p}_{\texttt{h}}^k,f,\mathcal{M}\bigr)
    +
    g\bigl(f,\bm{p}_{\texttt{G}}^k,\mathcal{M}\bigr),
$
where $d(\bm{p},\bm{q},\mathcal{M})$ is the shortest path length from
$\bm{p}$ to $\bm{q}$ within the known free region of~$\mathcal{M}$; and
$g(\bm{p},\bm{q},\mathcal{M})$ is the optimistic path length obtained by
treating unknown regions of~$\mathcal{M}$ as traversable.
\hfill $\blacksquare$
\end{definition}

\begin{definition}
\label{def:frontier_potential_gain}
Using unit length $l_0=1\,\mathrm{m}$, the \emph{potential gain} of frontier
$f\in\mathcal{F}(\mathcal{M})$ for rescuee travel is defined as:
\begin{equation}
    \gamma(f,\mathcal{M})
    \triangleq
    \sum_{k\in\widehat{\mathcal{K}}}
    \alpha_k\,
    \textsf{exp}\!\Bigl(
    [\delta_k(f,\mathcal{M})-\eta_k(f,\mathcal{M})]/l_0
    \Bigr),
    \label{eq:frontier_potential_gain}
\end{equation}
where
$\eta_k(f,\mathcal{M})\triangleq
\chi_k(f,\mathcal{M})
-\textbf{min}_{f'\in\mathcal{F}(\mathcal{M})}\chi_k(f',\mathcal{M})$
is the excess via-distance;
$\delta_k(f,\mathcal{M})\triangleq
L_k(\mathcal{M}_f^+)-L_k(\mathcal{M})$ measures the change in safe travel
distance. Here, $L_k$ is the path length from the rescuee's current position
to its guidance frontier, or goal if reachable, under the guidance rule in
Sec.~\ref{subsubsec:guidance_update}. For prediction only, $\mathcal{M}_f^+$
marks unknown cells visible from $f$ within the LiDAR range as free,
accounting for known occlusions. Finally,
$\alpha_k\triangleq
g(\bm{p}_{\texttt{h}}^k,\bm{p}_{\texttt{G}}^k,\mathcal{M})/
\bigl(\sum_{\hat{k}\in\widehat{\mathcal{K}}}
g(\bm{p}_{\texttt{h}}^{\hat{k}},\bm{p}_{\texttt{G}}^{\hat{k}},\mathcal{M})
+\varepsilon_L\bigr)$
is the urgency weight for rescuee~$\texttt{h}_k$ with $\varepsilon_L>0$.
\hfill $\blacksquare$
\end{definition}

The gain in \eqref{eq:frontier_potential_gain} favors frontiers that are close
to high-urgency via-routes and are expected to extend certified safe rescuee
motion. Hence, a frontier may be selected even if it mainly benefits one urgent
rescuee.
For the neighboring pair~$(i,j)$, the frontier assignment has the objective:
\begin{equation}
    \sum_{r\in\{i,j\}}
    \left[
    \gamma(f_r,\,\mathcal{M}_{ij})
    -
    w_d\, d\bigl(\bm{p}_r(t),\, f_r,\, \mathcal{M}_{ij}\bigr)
    \right],
    \label{eq:collaborative_frontier_selection}
\end{equation}
{where $f_i,f_j\in\mathcal{F}(\mathcal{M}_{ij})$ are candidate frontiers
for robots~$i,j$; and $w_d>0$ is the travel weight.}
{For $f_i^\star,f_j^\star$, the assignment procedure determine
the best robot--frontier pair by~\eqref{eq:collaborative_frontier_selection},
and assigns the other robot its best remaining frontier.}
If only one frontier is
available, both robots target it. If none exists, each proceeds to
its scheduled next event.

\subsubsection{Intermittent Coordination of Robot--Robot Meeting Events}
\label{subsubsec:next_rendezvous_update}

When a confirmed event $\sigma_{ij}^{m}$ is executed, neighboring robots $i$
and $j$ perform pairwise synchronization and compute the next meeting
event. Let $t_m\triangleq t_{ij}^{m}$.
Then, the next meeting is selected from the
feasible communication
corridor~$\mathcal{P}_{ij}^{m}\subset\mathcal{W}$,
which is the shortest collision-free path connecting the two selected frontiers~$f_i^\star$ and $f_j^\star$.
For $\bm{p}\in\mathcal{P}_{ij}^{m}$,
let~$T_i^{m}(\bm{p})$ and $T_j^{m}(\bm{p})$ be the predicted arrival times of
robots~$i$ and $j$ at $\bm{p}$. The tentative next meeting is computed as:
\begin{equation}
\begin{aligned}
    \widehat{\bm{p}}_{ij}^{m+1}
    &\triangleq
    \textbf{arg\,min}_{\bm{p}\in\mathcal{P}_{ij}^{m}}
    \textbf{max}
    \bigl\{
    T_i^{m}(\bm{p}),
    T_j^{m}(\bm{p})
    \bigr\},
    \\
    \widehat{t}_{ij}^{m+1}
    &\triangleq
    \textbf{max}
    \bigl\{
    T_i^{m}(\widehat{\bm{p}}_{ij}^{m+1}),
    T_j^{m}(\widehat{\bm{p}}_{ij}^{m+1})
    \bigr\};
\end{aligned}
\label{eq:rendezvous}
\end{equation}
{where $\widehat{\bm{p}}_{ij}^{m+1}$ is the tentative meeting location
and $\widehat{t}_{ij}^{m+1}$ is the earliest common arrival time there.}
{The corresponding meeting event is
$\widehat{\sigma}_{ij}^{m+1}\triangleq
(\texttt{com},i,j,
\widehat{\bm{p}}_{ij}^{m+1},
\widehat{t}_{ij}^{m+1})$,}
before which additional return and clearing events  may be inserted
as described in the sequel.

\begin{remark}
\label{rem:local_frontier_adaptation}
Between two confirmed meetings, robot $i$ may locally switch to a newly
observed frontier $f'$ if the switch improves the local frontier-travel tradeoff
induced by \eqref{eq:collaborative_frontier_selection} while still preserving
the next confirmed meeting with robot~$j$. Thus, local exploration remains
reactive without violating the confirmed robot--robot meeting commitment.
\hfill $\blacksquare$
\end{remark}

\subsection{Return-event Planning and Rescuee Guidance}
\label{sec:return_event}

\begin{figure}[!t]
  \centering
  \includegraphics[width=0.9\linewidth]{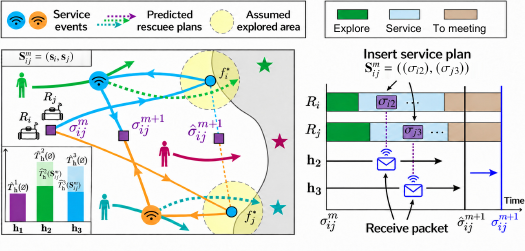}
  \vspace{-0.15in}
  \caption{Coordination of return plans~$\mathbf{S}^m_{ij}$,
    where the robots predict the reduction in travel time of all rescuees
    and minimize the predicted makespan.}
  \label{fig:return_service}
  \vspace{-0.2in}
\end{figure}

At the confirmed meetings, robots use fused information and exploration
targets to plan returns before their next meeting as shown in Fig.~\ref{fig:return_service}.
They generate guidance at each return contact.
During exploration, a robot initiates at most one final return per rescuee
when its position and a safe route to its destination are known.
Insertion must preserve the locations, order, and times of all subsequent
known meeting and clearance events; otherwise, the return is deferred.

\subsubsection{Collaborative Plans of Return Events}
\label{subsubsec:candidate_return_plans}
At $\sigma_{ij}^{m}$, a candidate \emph{return plan} is defined as follows:
\begin{equation}
    \mathbf{S}^m_{ij}
    \triangleq
    (\mathbf{s}_i,\mathbf{s}_j),
    \;
    \mathbf{s}_r
    \triangleq
    \bigl(
    \sigma_{r k_1},\cdots,
    \sigma_{r k_{L_r}}
    \bigr),
    \; r\in\{i,j\};
    \label{eq:return_plan_structure}
\end{equation}
where $L_r\ge 0$ and each
$\sigma_{r k_\ell}\triangleq
(\texttt{ret},\,r,\,\texttt{h}_{k_{\ell}},\,
\widehat{\bm{p}}_{r,\ell},\widehat t_{r,\ell})$ is a planned
robot--rescuee return event at location
$\widehat{\bm{p}}_{r,\ell}\in\mathcal{W}$ and time
$\widehat t_{r,\ell}>t_{ij}^{m}$ for $\ell=1,\cdots,L_r$;
and $\widehat t_{r,0}$ is the release time at frontier $f_r^\star$.
Starting from $(f_r^\star,\widehat t_{r,0})$, contacts are predicted
sequentially along rescuees' current guidance paths, accounting for robot
travel and rescuee motion.
A plan is feasible if rescuees are distinct, ordered contacts are reachable,
and the post-return robot states can still meet.
Robot $j$ excludes rescuees whose guidance may change after other confirmed
returns before its $(m+1)$-th successor meeting.

\subsubsection{Latency-aware Optimization of Return Plans}
\label{subsubsec:return_optimization}

Let $\mathfrak{S}_{ij}^{m}$ contain the feasible return plans at $\sigma_{ij}^{m}$.
A rescuee served at $\widehat t_{r,\ell}$ under $\mathbf S$ has predicted arrival time
$\widehat T_{\texttt h}^{k}(\mathbf S)=\widehat t_{r,\ell}
+\widehat L_k(\mathbf S)/v_h$.
Here, $\widehat L_k$ is the minimum remaining via-distance from the predicted
contact position on the guidance map derived from $\mathcal M_{f_r^\star}^{+}$,
or the shortest safe path length if the goal is reachable.
Let $\widehat t_{j,j^+}^{m+1}$ be $j$'s predicted meeting time with its
successor~$j^+$ in round~$m+1$.
An unvisited rescuee due to arrive by $\widehat t_{j,j^+}^{m+1}$ under current guidance
retains its arrival estimate. Otherwise, we set
$\widehat T_{\texttt h}^{k}(\varnothing)=\widehat t_{j,j^+}^{m+1}+\widehat L_k^0/v_h$,
with $\widehat L_k^0$ computed likewise on the current guidance map
from the rescuee's predicted position at $\widehat t_{j,j^+}^{m+1}$.
The two metrics are the worst predicted arrival time
$\overline{T}(\mathbf{S}_{ij}^{m})\triangleq\textbf{max}_{k\in\mathcal{K}}
\widehat T_{\texttt{h}}^{k}(\mathbf{S}_{ij}^{m})$ and the weighted return gain:
\begin{equation}
    G_{\texttt{ret}}(\mathbf{S}_{ij}^{m})
    \triangleq
    \sum_{r\in\{i,j\}}
    \sum_{\ell=1}^{L_r}
    \left[
    \alpha_{k_\ell}
    \Delta T_{\texttt{h}}^{k_\ell}(\mathbf{S}_{ij}^{m})
    -
    \varepsilon_t \Delta T_{r,\ell}
    \right],
    \label{eq:return_total_gain}
\end{equation}
where $\Delta T_{\texttt{h}}^{k_\ell}(\mathbf{S}_{ij}^{m})\triangleq
    \widehat T_{\texttt{h}}^{k_\ell}(\varnothing)-
    \widehat T_{\texttt{h}}^{k_\ell}(\mathbf{S}_{ij}^{m})$
is the expected reduction in the predicted arrival time of rescuee $\texttt{h}_{k_\ell}$ due to the planned return event,
$\Delta T_{r,\ell}\triangleq
\widehat t_{r,\ell}-\widehat t_{r,\ell-1}$ is the robot travel time for the
$\ell$-th inserted return event of robot $r$,
$\alpha_{k_\ell}$ is the urgency weight defined in
\eqref{eq:frontier_potential_gain}, and $\varepsilon_t>0$ penalizes robot time
spent on return-event navigation.
The return plan is selected using both metrics:
\begin{equation}
    \underset{\mathbf{S}_{ij}^{m}\in\mathfrak{S}_{ij}^{m}}{\textsf{LexMin}}
    \left(
    \overline{T}(\mathbf{S}_{ij}^{m}),
    -G_{\texttt{ret}}(\mathbf{S}_{ij}^{m})
    \right);
    \label{eq:return_opt}
\end{equation}
where $\textsf{LexMin}$ first minimizes the worst predicted arrival time
$\overline{T}$, then maximizes $G_{\texttt{ret}}$ among the minimizers,
favoring weighted rescuee-time savings while penalizing robot detours.

\subsubsection{Guidance Plan Update for Rescuees at Return Events}
\label{subsubsec:guidance_update}
After the return plan~$\mathbf{S}_{ij}^{m,\star}$ is selected,
return events in~$\mathbf{s}_r^\star$ are inserted \emph{before}
their next meeting $\sigma_{ij}^{m+1}$ for each~$r\in\{i,j\}$,
and $\sigma_{ij}^{m+1}$ is updated by~\eqref{eq:rendezvous}.
When robot~$r$ returns to~$\texttt{h}_k$ at~$t_s$, it updates the
rescuee's map~$\mathcal{M}_{\texttt{h}}^k$ by fusing their local maps.
Let~$\mathcal{D}_k$ denote the union of known uncleared risk regions.
The risk envelope is given by~$\mathcal{Z}_k \triangleq
\bigcup_{\bm{q}\in\mathcal{B}_k}
\Upsilon(\bm{q},\mathcal{M}_{\texttt{h}}^k)$,
and the refined guidance map is
\begin{equation}
\widetilde{\mathcal{M}}_k(t_s) \triangleq
\textsf{GuideMap}(\mathcal{M}_{\texttt{h}}^k,\mathcal{Z}_k,\mathcal{D}_k),
\label{eq:conservative_guidance_map}
\end{equation}
where $\mathcal{B}_k$ is the boundary of the fused map.
For a virtual source at~$\bm{q}$, $\Upsilon$ is given by~\eqref{eq:risk_region}
with radius~$\bar\rho$ and line of sight restricted to known free space.
Here, $\textsf{GuideMap}$ marks cells in~$\mathcal{D}_k$ as obstacles and
those in~$\mathcal{Z}_k\setminus\mathcal{D}_k$ as unknown.
This relabeling applies only to rescuee guidance. Robots use the original
occupancy map for frontier extraction and navigation.
Robot~$r$ communicates with $\texttt{h}_{k}$ and sends the \emph{guidance plan}:
\begin{equation}
    U_{\texttt{h}}^{k}(t_s)
    \triangleq
    \bigl(
    \widetilde{\mathcal{M}}_{k}(t_s),
    \bm{g}_{k}(t_s),
    \pi_{k}(t_s)
    \bigr),
    \label{eq:guidance_path_update}
\end{equation}
where $\bm{g}_k(t_s)$ is the destination if safely reachable; otherwise,
it minimizes $\chi_k$ over reachable frontiers of the refined map.
$\pi_k(t_s)$ is a shortest path from the rescuee's current position to
$\bm{g}_k(t_s)$, restricted to the traversable free region.
After receiving
$U_{\texttt{h}}^{k}(t_s)$, rescuee~$\texttt{h}_{k}$
follows~$\pi_{k}(t_s)$. If the waypoint is a frontier, the rescuee waits
until a later return event.

\subsection{Collaborative Risk Clearance}
\label{subsec:risk_clearing}

\begin{figure}[!t]
  \centering
  \includegraphics[width=0.9\linewidth]{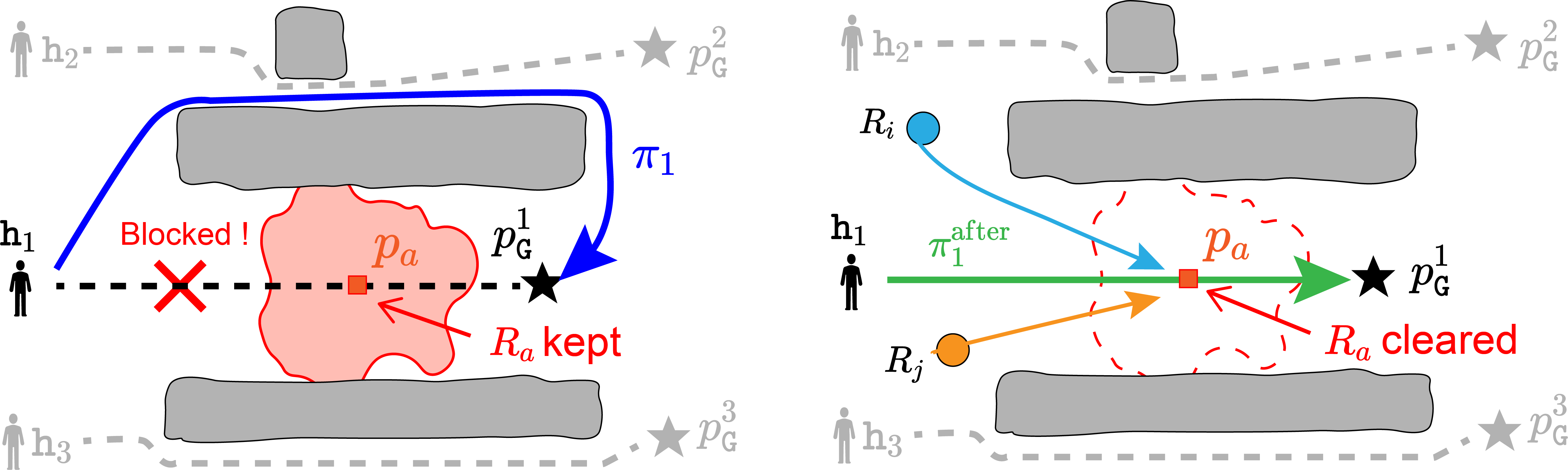}
  \vspace{-0.1in}
    \caption{Evaluation of potential gain for risk clearance during
      rescuee guidance, without (\textbf{Left}) and with
      collaborative clearance (\textbf{Right}) by robots~$i,j$.}
    \label{fig:clearance_gain}
  \vspace{-0.2in}
\end{figure}

\begin{algorithm}[t!]
\footnotesize
\caption{Collaborative Escorting by~\texttt{SCOUTS}$(\cdot)$}
\label{alg:scouts_online}
\KwIn{$\{D_i,\Gamma_i\}_{i\in\mathcal N}$ and
$\{\Gamma_{\texttt{h}}^k\}_{k\in\mathcal K}$}
\KwOut{Joint plan $\widehat{\Gamma}$}

Initialize local data~$\{D_i\}$ and local plans~$\{\Gamma_i\}$\;

\While{$\exists k\in\mathcal K$ with
$\bm{p}_{\texttt{h}}^k\ne\bm{p}_{\texttt{G}}^k$}{
    \ForEach{$i\in\mathcal N$ \textbf{in parallel}}{
        Update $D_i$ by local sensing, contacts and execution of $\Gamma_i$\;
        \If{A new final return to $\texttt{h}_k$ preserves commitments}{
        Insert $\sigma_{ik}$ as the next event in $\Gamma_i$\;
        }
        Check next action event in local plan~$\Gamma_i$\;
        \uIf{Return event~$\sigma_{ik}=(\texttt{ret},\,i,\,\texttt{h}_{k},\,
          \widehat{\bm{p}}_{ik},\widehat t_{ik})$ in~\eqref{eq:return_plan_structure}}{
          Wait for~$\texttt{h}_k$ at $\widehat{\bm{p}}_{ik}$\;
          Fuse the local maps~$\mathcal{M}_i$ and~$\mathcal{M}_{\texttt{h}}^k$\;
          Form~$U_{\texttt{h}}^k$ from~$\mathcal{M}_{\texttt{h}}^k$ by~\eqref{eq:conservative_guidance_map}--\eqref{eq:guidance_path_update} and send it to~$\texttt{h}_k$\;
        }
        \uElseIf{Meeting event~$\sigma_{ji}^{\ell}$ in~\eqref{eq:rr_meeting_event}}{
            Wait until robots $i,j$ both reach~$\bm{p}_{ji}^{\ell}$\;
            Fuse $D_i$ and $D_j$ under \eqref{eq:comm-cond}\;
            Select frontiers $(f_j^\star,f_i^\star)$ by
            \eqref{eq:frontier_potential_gain}--\eqref{eq:collaborative_frontier_selection}\;
            Compute next meeting~$\widehat{\sigma}_{ji}^{\ell+1}$ by \eqref{eq:rendezvous}\;
            Optimize return plans~$\mathbf{S}_{ji}^{\ell,\star}$ by
            \eqref{eq:return_total_gain}--\eqref{eq:return_opt}\;
            \If{No known pending clearance for robot $i$}{
                Select clearance~$m_{ji}^{\star}$ by
                \eqref{eq:clear_gain}--\eqref{eq:risk_clear_select}\;
            }
            Update local plan~$\Gamma_i$ and $\Gamma_j$\;
        }
        \uElseIf{Meeting event~$\sigma_{ij}^{\ell}$ in~\eqref{eq:rr_meeting_event}}{
            Wait until robots $i,j$ both reach~$\bm{p}_{ij}^{\ell}$\;
            Get updated plan $\Gamma_i$ from robot $j$\;
        }
        \uElseIf{Clearance~$\sigma^{m}_{i}=(\texttt{clr},\widehat{\mathcal N}_m,\mathcal R_m,t_m)$}{
          Wait until all robots in $\widehat{\mathcal N}_m$ reach~$\mathcal R_m$\;
          Clear risk~$\mathcal R_m$ and mark it as cleared in local maps\;
        }
    }
}
\end{algorithm}

Clearance can shorten the detours of all rescuees or reopen a route blocked by a
known risk, as shown in Fig.~\ref{fig:clearance_gain}.

\subsubsection{Candidate Risks and Clearance Teams}
\label{subsubsec:clearing_team_construction}

At meeting $\sigma_{ij}^{\ell}$, robots $i$ and $j$ fuse information and consider
the clearance tasks over the uncleared risk regions in the joint map~$\mathcal{M}_{ij}$.

\begin{definition}
\label{def:clearing_candidates}
Let $\widehat{\mathcal{R}}_{ij}(t_{ij}^{\ell})\subseteq\overline{\mathcal{R}}$
be the known uncleared risks in $\mathcal M_{ij}$. For each such $m$,
the clearance team $\widehat{\mathcal N}_m$ consists of the first $\widehat N_m$
robots in ring order from $i$ toward $j$.
\hfill $\blacksquare$
\end{definition}

\subsubsection{Gain Estimation of Risk Clearance}
\label{subsubsec:clearing_benefit_evaluation}
For each $\texttt{h}_k\in\widehat{\mathcal{H}}$, let $T_k^0$ and $T_k^m$
predict arrival time without and with clearance of $\mathcal R_m$, respectively,
using the same guidance rule in Sec.~\ref{subsubsec:guidance_update}.
Each adds the predicted return-contact time to the remaining rescuee travel
time from that contact position under the corresponding guidance map.
Contact times follow known event schedules and, for $T_k^m$, account for
clearance completion and subsequent result delivery. The clearance gain is:
\begin{equation}
E_m\triangleq
\sum_{\texttt{h}_k\in\widehat{\mathcal{H}}}
{\alpha}_k\,
\textbf{max}\big\{0,\,(T_k^0-T_k^m)\big\}
-\frac{\widehat{N}_m}{N}\tau_m,
\label{eq:clear_gain}
\end{equation}
where ${\alpha}_k$ is the urgency
weight from~\eqref{eq:frontier_potential_gain};
$\widehat N_m\triangleq|\widehat{\mathcal N}_m|\ge N_m$ is the assigned
team size; and $\tau_m$ is the clearance duration. Hence,
\eqref{eq:clear_gain} compares the weighted reduction in predicted
arrival times against the team effort for clearance.

\subsubsection{Plan-consistent Clearance Insertion}
\label{subsubsec:plan_consistent_clearing}

For each candidate risk region $\mathcal{R}_m$, let
$\widehat{\mathcal{N}}_m$ be the required robot set, and let
$(\bm{p}_{r,m}^{\texttt{rel}},t_{r,m}^{\texttt{rel}})$ denote the earliest
release state of robot $r\in\widehat{\mathcal{N}}_m$ after completing all
preceding committed entries known to the planning pair. The earliest completion time is
\begin{equation}
t_{m|ij}^{\texttt{end}}\triangleq
\underset{r\in\widehat{\mathcal{N}}_m}{\textbf{max}}
\left(
t_{r,m}^{\texttt{rel}}
+
\frac{
d\!\left(
\bm{p}_{r,m}^{\texttt{rel}},
\bm{p}_{m}^{\texttt{clr}},
\mathcal{M}_{r}(t_{ij}^{\ell})
\right)
}{v_r}
\right)
+\tau_m,
\label{eq:clear_time}
\end{equation}
where $\bm{p}_{m}^{\texttt{clr}}$ and $\tau_m$ are the location and
duration of clearance. Let~$\widehat{\mathcal{R}}_{ij}^{\texttt{fes}}$ denote the subset of
candidate risks, whose assignments can reach all required robots through the scheduled
ring meetings.
Candidates must also satisfy
$\textbf{max}_{k\in\widehat{\mathcal K}}T_k^m<
\textbf{max}_{k\in\widehat{\mathcal K}}T_k^0$,
so clearance strictly reduces the predicted worst arrival time. If
$\widehat{\mathcal{R}}_{ij}^{\texttt{fes}}=\varnothing$, no clearance is
inserted. Otherwise, this pair selects risk regions to clear by:
\begin{equation} m_{ij}^{\star}(t_{ij}^{\ell})\triangleq
  \underset{m:\,\mathcal{R}_m\in \widehat{\mathcal{R}}_{ij}^{\texttt{fes}}}
           {\textbf{argmax}} \,\{E_m\}, \label{eq:risk_clear_select}
\end{equation}
where $E_m$ is the clearance gain from~\eqref{eq:clear_gain}. If
$E_{m_{ij}^{\star}}\le 0$, no clearance is inserted. Otherwise, for each
involved robot~$r\in\widehat{\mathcal{N}}_{m_{ij}^{\star}}$, the
collaborative clearance entry is
$
\sigma^{m_{ij}^{\star}}_{r}=(\texttt{clr},\widehat{\mathcal{N}}_{m_{ij}^{\star}},
\mathcal{R}_{m_{ij}^{\star}},t_{m_{ij}^{\star}|ij}^{\texttt{end}}-\tau_{m_{ij}^{\star}})
$, which is propagated along the ring as a binding assignment.
Each assigned robot completes its preceding commitments and then executes
clearance at the scheduled time. When clearance is planned, affected
downstream events are shifted to start no earlier than
$t_{m_{ij}^{\star}|ij}^{\texttt{end}}$, and revised times reach all affected
robots before execution.

\begin{figure}[t]
  \centering
  \includegraphics[width=0.95\linewidth]{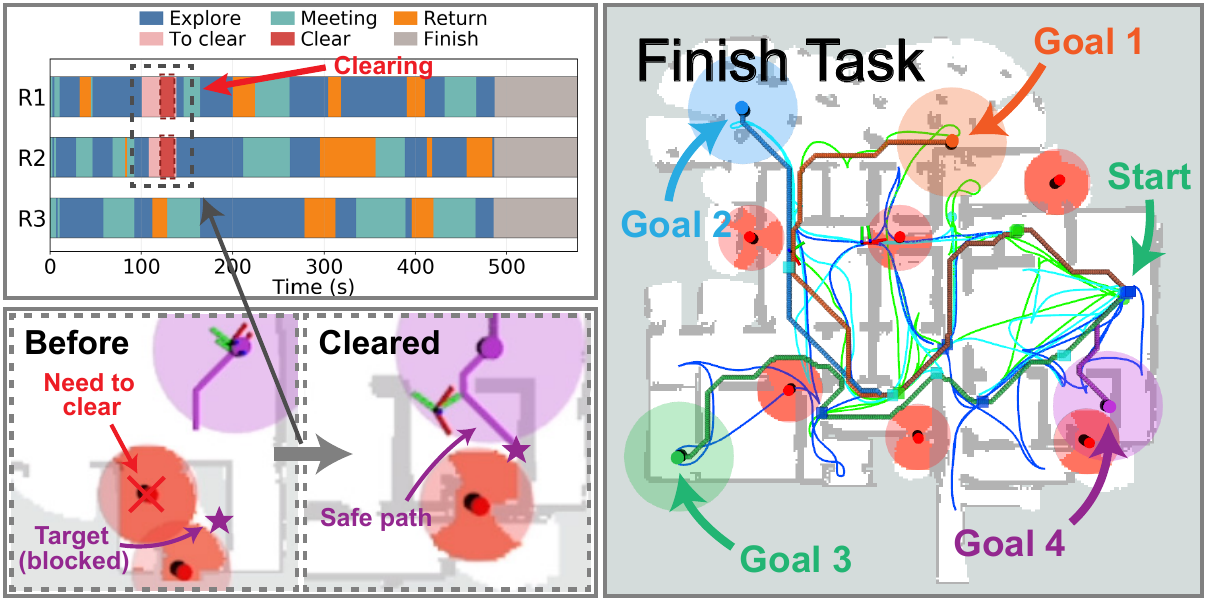}
  \vspace{-0.1in}
  \caption{Results of~$3$ robots and $4$ rescuees with risk clearance in {Office-2}.
    \textbf{Top-left}: Gantt chart for the robots,
    including exploration, robot meetings, return, travel to the clearance site, and clearance.
    \textbf{Bottom-left}: guidance path before and after the risk clearance.
    \textbf{Right}: final robot and rescuee trajectories.}
  \label{fig:test_sim_2}
  \vspace{-0.15in}
\end{figure}

\begin{figure}[t]
  \centering
  \includegraphics[width=0.95\linewidth]{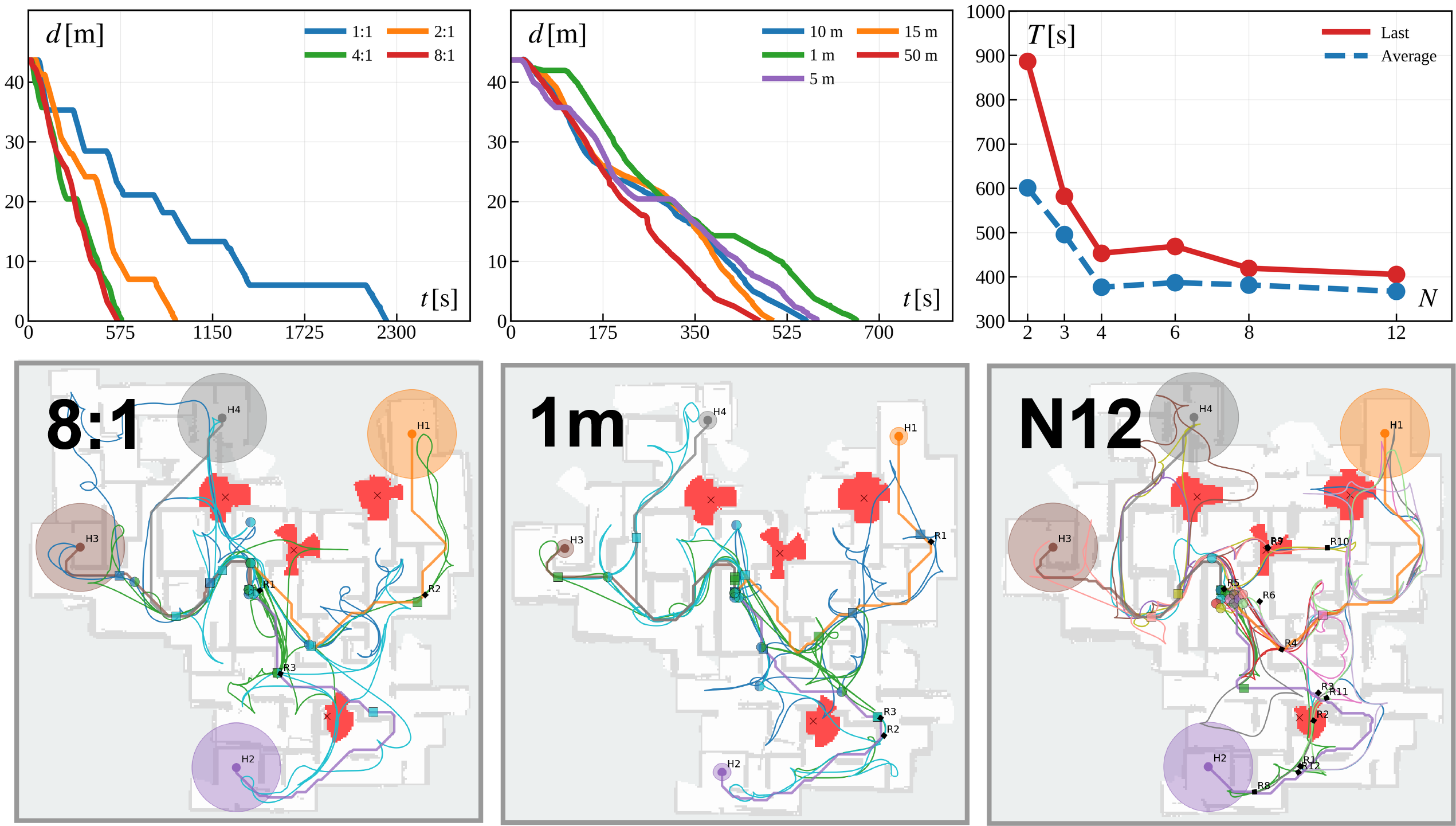}
  \vspace{-0.15in}
  \caption{Sensitivity to the robot--rescuee speed ratio (\textbf{Left}), communication range (\textbf{Middle}),
    and team size (\textbf{Right}).
    Note that $d$ denotes the remaining path length to destinations
    averaged over~$4$ rescuees.}
  \label{fig:sensitivity}
  \vspace{-0.15in}
\end{figure}

\subsection{Overall Analysis}
\label{subsec:online}

\subsubsection{Online Execution and Adaptation}
\label{subsubsec:online_execution}
In Alg.~\ref{alg:scouts_online}, each robot $i$ follows its plan $\Gamma_i$
and updates its local data $D_i$ in parallel with its peers. It may switch
to a new, higher-scoring frontier if it can still reach the next meeting
on time as shown in Remark~\ref{rem:local_frontier_adaptation}. Given the
location of a rescuee and a safe route to its goal, $i$ may insert a final return if
its commitments permit as discussed in Sec.~\ref{sec:return_event}.
At $\sigma_{ij}^{\ell}$, robots $i$ and $j$ fuse their local maps, along with
the risk regions, rescuee records and communication histories. Robot $j$ revises the remaining
parts of both plans. It assigns frontiers, schedules the next meeting and
intervening returns, and tests clearance for feasibility and gain
under~\eqref{eq:clear_gain}--\eqref{eq:risk_clear_select}.
At a return contact, the robot sends the guidance packet~\eqref{eq:guidance_path_update}.
The rescuee follows the safe path and waits for the next update if the path
ends at a frontier. All assigned robots work together at the clearance
site for $\tau_m$ before marking the risk as cleared in their maps.

\subsubsection{Complexity Analysis}
\label{subsubsec:complexity}
A shortest-path query on an $n$-cell grid costs $\mathcal O(n\log n)$.
With $F_i$ local frontiers and $\widehat H=|\widehat{\mathcal H}|$ active
rescuees, frontier rescoring and guidance recomputation cost
$\mathcal O(F_i\widehat H\,n\log n)$ per local update.
In this distributed framework, each meeting jointly revises
only the plans of the two participating robots by evaluating $F_{ij}$
frontiers on the fused map, $P_{ij}$ rendezvous samples, $S_{ij}$ feasible
return plans after pruning, and $M_{ij}$ known uncleared risks.
The cost is
$\mathcal{O}((F_{ij}\widehat{H}+P_{ij}+S_{ij}\widehat{H}
+M_{ij}(\widehat{H}+N_{\max}))\,n\log n)$,
where $N_{\max}$ is the maximum clearance-team size.
Each risk requires the estimation of travel time for the rescuees and assigned robots;
and its assignments for clearance propagate through pairwise meetings.

\section{Numerical Experiments}\label{sec:experiments}

The proposed framework is evaluated through numerical simulations and
hardware experiments. It is implemented in \texttt{Python3} and \texttt{C++}
within \texttt{ROS} via simulator \texttt{Stage} and visualizer~\texttt{RViz}.
All results are obtained on a desktop computer with
an Intel Core i7-13700KF CPU. Simulation and experiment videos
are provided as supplementary files.

\subsection{System Setup}\label{subsec:system}
Up to~$12$  differential-drive robots and $4$ rescuees are deployed.
Three workspaces are considered: \emph{Office-1}, a
$50\,\mathrm{m}\times50\,\mathrm{m}$ office environment with narrow passages
and dense obstacles; \emph{Office-2}, a $50\,\mathrm{m}\times50\,\mathrm{m}$
office environment surrounded by forest regions; and \emph{Cave}, a
$65\,\mathrm{m}\times57\,\mathrm{m}$ subterranean environment with multiple tunnels.
These workspaces are shown in Figs.~\ref{fig:overall}(a), \ref{fig:test_sim_2},
and~\ref{fig:clear_time}, respectively.
For the comparison study in Table~\ref{tab:baseline_compare},
each workspace contains two fixed cases:
Case~1 uses $2$ robots and $2$ rescuees, whereas Case~2 uses $3$ robots and
$4$ rescuees.
Occupancy-grid mapping~\cite{moravec1985high} is used at
$0.2\,\mathrm{m}$ resolution, and local maps are built by
\texttt{gmapping}. Each robot uses the \texttt{move\_base} navigation stack,
has an $8\,\mathrm{m}$ sensing range, a maximum translational speed of
$0.8\,\mathrm{m/s}$, and a maximum angular speed of $2.0\,\mathrm{rad/s}$.
Each rescuee moves at up to $0.2\,\mathrm{m/s}$. Robot--robot and
robot--rescuee communication are available only within $5\,\mathrm{m}$.
Robots and rescuees can merge exchanged maps using
\texttt{multirobot\_map\_merge}.
Unless stated otherwise, a risk-clearance action requires two robots to remain
at an admissible clearance location for $15\,\mathrm{s}$.
{The experiments set $w_d=0.5$ in~\eqref{eq:collaborative_frontier_selection}
and $\varepsilon_t=0.3$ in~\eqref{eq:return_total_gain}.}

\subsection{Simulation Results}\label{subsec:simulation_results}

\subsubsection{Two-Rescuee Guidance}
\label{subsubsec:office1_case1}

As shown in Fig.~\ref{fig:overall}(a), the proposed framework is evaluated on
{Office-1} Case~1, which contains six risk regions.
All robots and rescuees start on the left and the destinations lie on the right.
Under the guidance of two robots, both rescuees reach their destinations safely
at $309.0\,\mathrm{s}$ and $361.4\,\mathrm{s}$, respectively,
with average speeds of $0.159\,\mathrm{m/s}$ and $0.124\,\mathrm{m/s}$.
The mission uses $5$ robot-robot meetings and $9$ return-service events,
with $43.7\%$ workspace coverage
and an average exploration rate of $3.02\,\mathrm{m^2/s}$.
Both rescuees finish with partial map coverage, illustrating that exploration
and information delivery prioritize task completion.

\subsubsection{Multi-Rescuee Guidance With Risk Clearance}
\label{subsubsec:office2_case2}

The {Office-2} Case~2 instance considers a more challenging task,
where 3 robots and 4 rescuees start from the right side of the workspace,
and the four destinations lie in different directions, as shown in Fig.~\ref{fig:test_sim_2}.
A risk is confirmed to block access to rescuee~$4$'s destination at $35.2\,\mathrm{s}$,
and the clearance plan is communicated to that rescuee at
$36.3\,\mathrm{s}$. The rescuee is
instructed to wait near the blocked area
until clearance at $136.3\,\mathrm{s}$, and then proceeds to the destination.
Finally, all four rescuees reach their destinations safely,
with arrival times of $577.8\,\mathrm{s}$, $574.8\,\mathrm{s}$, $565.9\,\mathrm{s}$,
and $174.4\,\mathrm{s}$, respectively.
The mission contains $9$ robot-robot meetings and $17$ return-service events,
with a final exploration coverage of only $65.5\%$.
Return-service guidance and collaborative clearance can enable progress,
despite the blockage during exploration.

\subsection{Sensitivity Analyses}\label{subsec:parameter}

\begin{figure}[t]
  \centering
  \includegraphics[width=0.95\linewidth]{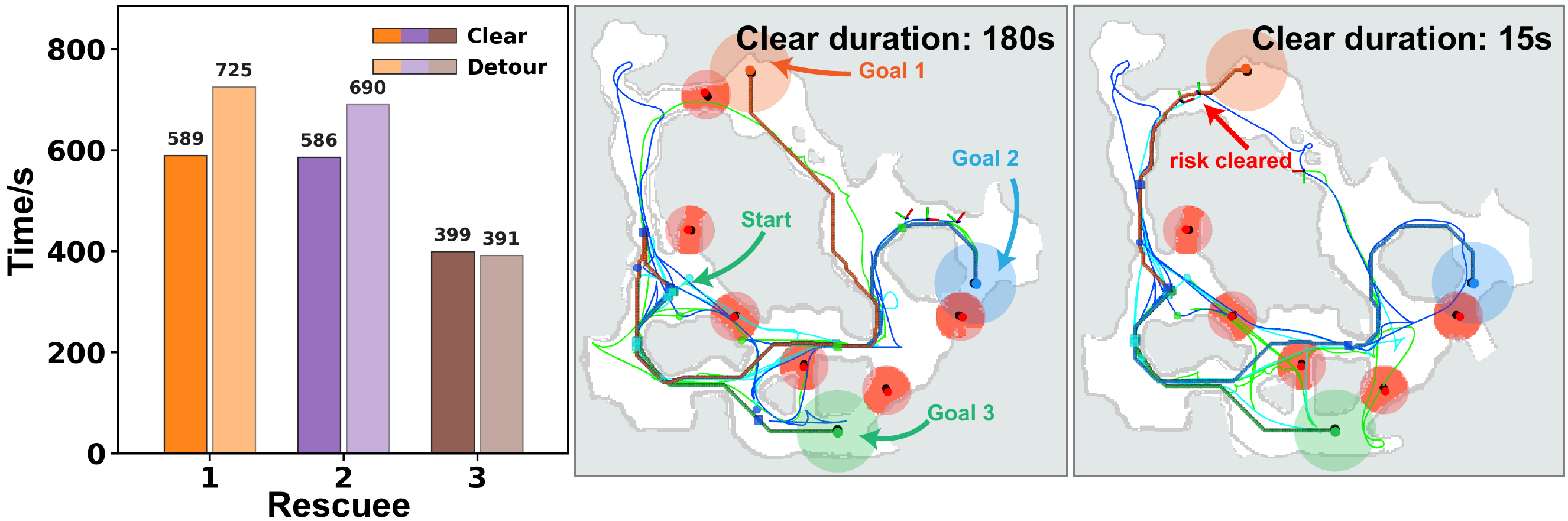}
  \vspace{-0.1in}
  \caption{Effect of clearance duration in a separate task with
  $3$ robots and $3$ rescuees in the Cave workspace.
  \textbf{Left}: comparison of rescuee arrival times for clearing
  and detouring.
  \textbf{Middle}: Longer duration encourages detours, with clearance requiring $180\,\mathrm{s}$.
  \textbf{Right}: Fast clearance is preferred to reduce overall task time, with clearance requiring $15\,\mathrm{s}$.}
  \label{fig:clear_time}
  \vspace{-0.15in}
\end{figure}

Sensitivity to the robot--rescuee speed ratio, communication range, and
team size is evaluated in Fig.~\ref{fig:sensitivity}, with rescuee speed fixed
at $0.2\,\mathrm{m/s}$. Increasing the speed ratio from $1{:}1$ to $2{:}1$
reduces the final arrival time from about $2230$ to $917.9\,\mathrm{s}$.
Further gains diminish, with $582.1\,\mathrm{s}$ at $4{:}1$ and
$552.7\,\mathrm{s}$ at $8{:}1$, as rescuee motion becomes the bottleneck.
Communication range has a weaker effect, with an increase from $1$ to
$50\,\mathrm{m}$ reducing the final arrival time from $655.6$ to $468.9\,\mathrm{s}$.
Increasing the team size from $2$ to $4$ reduces this time from about $886$
to $453\,\mathrm{s}$. Further gains are nonmonotone and marginal, reaching
$405.5\,\mathrm{s}$ with $12$ robots, while mean arrival times remain
$367.2$--$387.0\,\mathrm{s}$ for teams of at least four robots.
Lastly, Fig.~\ref{fig:clear_time} shows that clearance is selected only when its duration is sufficiently short:
in the separate Cave task with $3$ robots and $3$ rescuees,
a long clearance time at $180\,\mathrm{s}$ yields detouring preferable,
whereas a short clearance time at $15\,\mathrm{s}$ makes clearance beneficial,
consistent with \eqref{eq:clear_gain}--\eqref{eq:risk_clear_select}.

\subsection{Comparisons}\label{subsec:comparison}

\begin{figure}[t]
  \centering
  \includegraphics[width=0.95\linewidth]{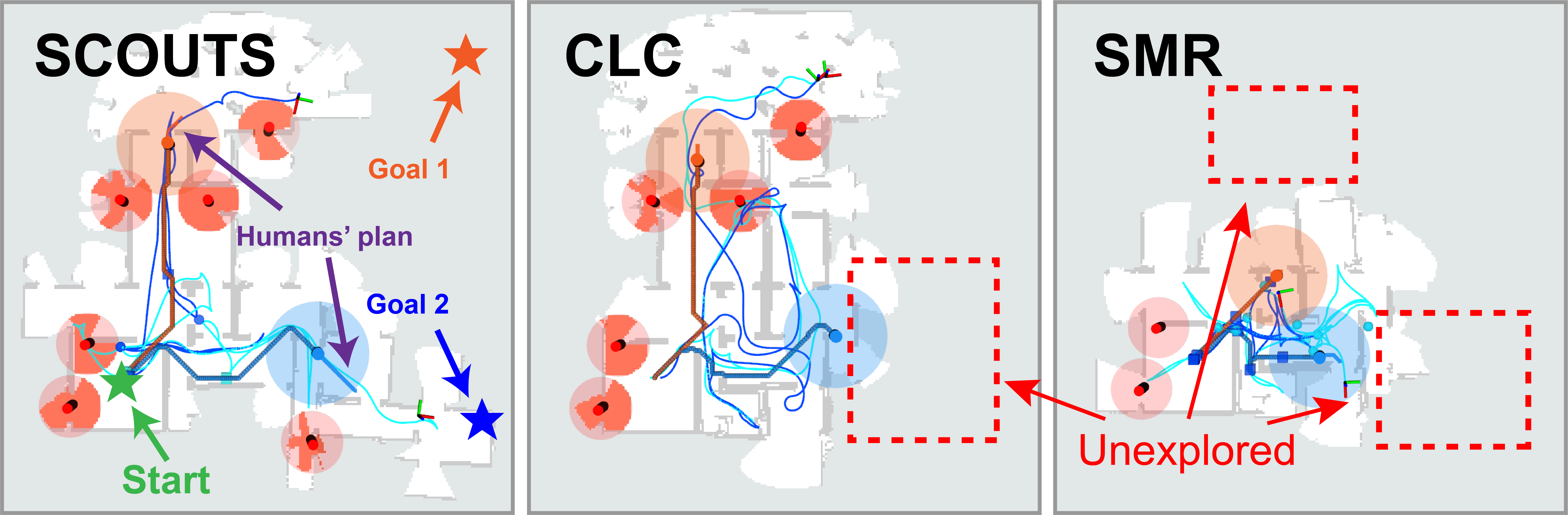}%
  \vspace{-0.1in}
  \caption{{Exploration progress of SCOUTS, CLC, and SMR after
  the same elapsed mission time in Office-2 Case~1.}
  Red dashed boxes mark regions still unexplored by the baselines.}
  \label{fig:compare_fig}
  \vspace{-0.1in}
\end{figure}

{The proposed SCOUTS is compared with five baselines.}
\textbf{S-BG} follows BodyGuards~\cite{tian2026bodyguards} to select
frontiers and plan returns for one assigned rescuee per robot.
Assignments are negotiated at robot meetings. The communication baselines
adapt mechanisms from prior work, with compatible task planning and,
where applicable, clearance: \textbf{CLC} maintains a connected relay chain during exploration,
inspired by~\cite{kim2026relay}; \textbf{PGR} periodically gathers all robots
at a planned location, using the team-wide synchronization mechanism
in~\cite{silva2024communication}; and \textbf{SMR} assigns one robot to carry
information between rescuees and explorers, following the messenger concept
in~\cite{wang2025messenger}. \textbf{GFS} replaces the proposed frontier
valuation with greedy boundary-point selection. The
metrics are the final arrival time and the average arrival time across all
rescuees. For each case defined in Sec.~\ref{subsec:system},
each method is evaluated over~$5$ trials.

\begin{table}[!t]
\centering
\caption{Comparison with baselines across three workspaces and two fixed task cases averaged over five runs.}
\label{tab:baseline_compare}
\scriptsize
\setlength{\tabcolsep}{2.6pt}
\renewcommand{\arraystretch}{0.95}
\resizebox{\columnwidth}{!}{%
\begin{tabular}{lllrrrrrr}
\toprule
\multirow{2}{*}{Scene} & \multirow{2}{*}{Case} & \multirow{2}{*}{Metric}
& \multicolumn{6}{c}{Method} \\
\cmidrule(lr){4-9}
& & & {\textbf{SCOUTS}} & S-BG & PGR & CLC & GFS & SMR \\
\midrule
\multirow{4}{*}{Office-1}
& \multirow{2}{*}{Case 1} & Final
& \textbf{384} & 463 & 488 & 603 & 629 & 488 \\[2pt]
& & Avg.
& \textbf{365.0} & 386.5 & 463.0 & 574.5 & 608.0 & 468.5 \\
\cmidrule(lr){2-9}
& \multirow{2}{*}{Case 2} & Final
& \textbf{583} & 654 & 847 & 909 & 935 & 722 \\[2pt]
& & Avg.
& 521.5 & \textbf{488.3} & 647.5 & 734.8 & 771.5 & 598.5 \\
\midrule
\multirow{4}{*}{Office-2}
& \multirow{2}{*}{Case 1} & Final
& \textbf{491} & 607 & 679 & 589 & 744 & 738 \\[2pt]
& & Avg.
& \textbf{459.8} & 535.8 & 668.0 & 522.0 & 644.1 & 647.3 \\
\cmidrule(lr){2-9}
& \multirow{2}{*}{Case 2} & Final
& \textbf{630} & 799 & 771 & 751 & 948 & 703 \\[2pt]
& & Avg.
& \textbf{540.0} & 603.3 & 662.0 & 573.5 & 627.3 & 596.5 \\
\midrule
\multirow{4}{*}{Cave}
& \multirow{2}{*}{Case 1} & Final
& \textbf{773} & 785 & 1104 & 1216 & 955 & 1476 \\[2pt]
& & Avg.
& 748.0 & \textbf{725.0} & 1006.0 & 1036.0 & 883.0 & 1111.0 \\
\cmidrule(lr){2-9}
& \multirow{2}{*}{Case 2} & Final
& \textbf{989} & 1051 & 1041 & 1475 & 1749 & 1133 \\[2pt]
& & Avg.
& 702.0 & \textbf{697.5} & 768.8 & 1010.5 & 1116.8 & 727.0 \\
\bottomrule
\end{tabular}%
}
\end{table}

It can be seen from Table~\ref{tab:baseline_compare} that SCOUTS achieves the
lowest final arrival time in all six cases. Averaging the per-case percentage
reductions gives $12.6\%$, $22.2\%$, $29.1\%$, $34.4\%$,
and $24.1\%$ relative to \textsc{S-BG}, \textsc{PGR}, \textsc{CLC},
\textsc{GFS}, and \textsc{SMR}, respectively.
The largest average reduction is against \textsc{GFS}, supporting task-aware
frontier selection: in Cave Case~2, final arrival falls from $1749$ to
$989\,\mathrm{s}$, a $43.5\%$ reduction.
{In Cave Case~1, SCOUTS takes $773\,\mathrm{s}$ versus
$1476\,\mathrm{s}$ for \textsc{SMR}.}
Although \textsc{S-BG} achieves lower mean arrival times in three cases,
its final arrival time remains higher. {In Office-1 Case~2,
SCOUTS reduces final arrival time from $654$ to $583\,\mathrm{s}$ while
increasing the mean from $488.3$ to $521.5\,\mathrm{s}$, illustrating a
tradeoff consistent with the min--max objective in~\eqref{eq:objective}.}
Fig.~\ref{fig:compare_fig} shows faster task-relevant exploration than
\textsc{CLC} and \textsc{SMR} at the same elapsed time in Office-2 Case~1.

\subsection{Hardware Experiments}\label{subsec:hardware}

\begin{figure}[t]
  \centering
  \includegraphics[width=0.95\linewidth]{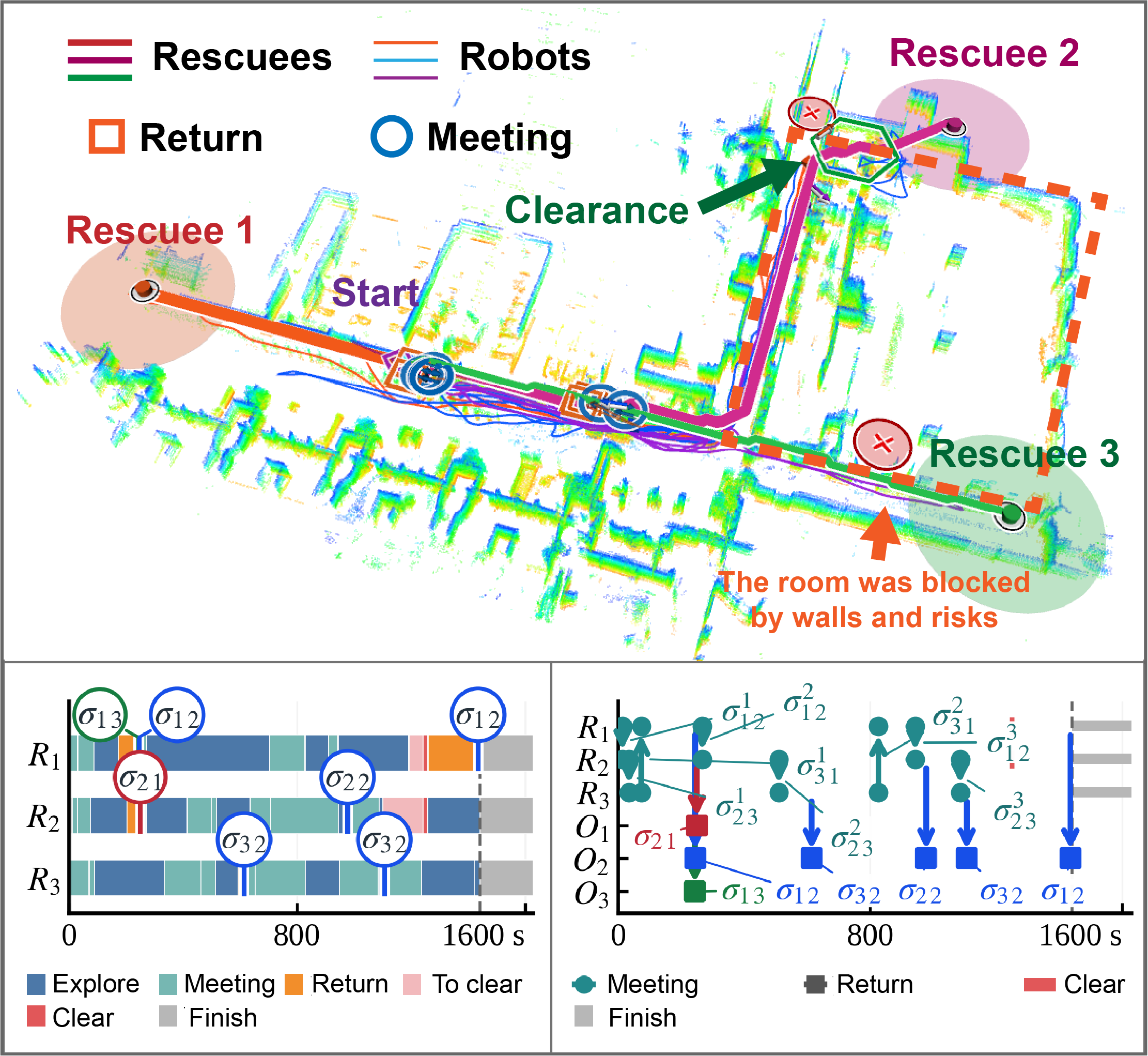}
  \vspace{-0.1in}
  \caption{Hardware experiment. \textbf{Top}: point-cloud map showing robot and
  rescuee guidance trajectories as thin and thick lines.
  \textbf{Bottom-left}: robot schedules for exploration, robot meetings,
  return service, travel to clearance sites, and collaborative clearance.
  \textbf{Bottom-right}: timeline of robot--robot meetings,
  return contacts with rescuees, and risk-clearance events.}
  \label{fig:real_exp}
  \vspace{-0.15in}
\end{figure}

Three Scout-mini ground robots serve three rescuees in a
$75\,\mathrm{m}\times50\,\mathrm{m}$ office environment,
with the initial configuration shown in Fig.~\ref{fig:overall}(c)
and Fig.~\ref{fig:real_exp}.
Each robot carries a 16-channel LiDAR. The robots and rescuees
use AP-DLINK1402A ad-hoc network devices, with information exchange restricted to
a $5\,\mathrm{m}$ communication range. Rescuees receive map updates through in-range contacts and get
their guidance paths within locally known safe regions at scheduled returns.

Among the three prescribed risk regions of radius $1.5\,\mathrm{m}$,
one blocks the route of rescuee~$2$ and requires collaborative clearance
by two robots. The robots execute seven return contacts, including consecutive
visits by robot~$1$ to rescuees~$3$ and $2$ at $243.87$ and $245.01\,\mathrm{s}$.
Rescuee~$2$ receives five of the seven contacts, including updates from all
three robots, reflecting its repeated need for guidance along the blocked route.
Following the announcement of a clearance plan at approximately
$1176.80\,\mathrm{s}$, robots~$1$ and $2$ arrive within the clearance range
and jointly clear the risk from $1242.29\,\mathrm{s}$ to $1257.29\,\mathrm{s}$.
Robot~$1$ subsequently delivers clearance confirmation to rescuee~$2$ at
$1435.40\,\mathrm{s}$.
Thus, preparation takes $65.50\,\mathrm{s}$, joint clearance $15.00\,\mathrm{s}$,
and subsequent result delivery $178.11\,\mathrm{s}$; clearance completion
does not immediately update the rescuee's local knowledge.
All three rescuees follow the delivered guidance and reach their destinations
at $336.60$, $1627.20$, and $586.30\,\mathrm{s}$.

\section{Conclusion}\label{sec:conclusion}
This letter presented \textbf{SCOUTS}, which coordinates task-aware exploration,
return-service guidance, and collaborative risk clearance under intermittent
communication. Simulations demonstrate reduced final rescuee arrival times
compared with the baselines, while hardware experiments validate practical feasibility.
Future work will incorporate predictive maps, semantic information, and
richer human-intent models.

\bibliographystyle{IEEEtran}
\bibliography{contents/references}

@ARTICLE{murphy2004rescue,
  author={Murphy, R.R.},
  journal={IEEE Transactions on Systems, Man, and Cybernetics, Part C (Applications and Reviews)}, 
  title={Human-robot interaction in rescue robotics}, 
  year={2004},
  volume={34},
  number={2},
  pages={138-153},
  }

@article{petravcek2021large,
  title={Large-scale exploration of cave environments by unmanned aerial vehicles},
  author={Petr{\'a}{\v{c}}ek, Pavel and Kr{\'a}tk{\`y}, V{\'\i}t and Petrl{\'\i}k, Mat{\v{e}}j and B{\'a}{\v{c}}a, Tom{\'a}{\v{s}} and Kratochv{\'\i}l, Radim and Saska, Martin},
  journal={IEEE Robotics and Automation Letters},
  volume={6},
  number={4},
  pages={7596--7603},
  year={2021},
  publisher={IEEE}
}

@article{cao2023tare,
author = {C. Cao  and H. Zhu  and Z. Ren  and H. Choset  and J. Zhang },
title = {Representation granularity enables time-efficient autonomous exploration in large, complex worlds},
journal = {Science Robotics},
volume = {8},
number = {80},
pages = {eadf0970},
doi = {10.1126/scirobotics.adf0970},
year = {2023},
}

@inproceedings{yamauchi1997frontier,
  title={A frontier-based approach for autonomous exploration},
  author={Yamauchi, Brian},
  booktitle={IEEE International Symposium on Computational Intelligence in Robotics and Automation (CIRA)},
  pages={146--151},
  year={1997}
}

@article{burgard2005coordinated,
  title={Coordinated multi-robot exploration},
  author={Burgard, Wolfram and Moors, Mark and Stachniss, Cyrill and Schneider, Frank E},
  journal={IEEE Transactions on robotics},
  volume={21},
  number={3},
  pages={376--386},
  year={2005},
}

@article{zhou2023racer,
  title={Racer: Rapid collaborative exploration with a decentralized multi-uav system},
  author={Zhou, Boyu and Xu, Hao and Shen, Shaojie},
  journal={IEEE Transactions on Robotics},
  volume={39},
  number={3},
  pages={1816--1835},
  year={2023},
  publisher={IEEE}
}

@article{liu2025flare,
  author  = {Liu, Xinyang and Lin, Min and Li, Shengbo and Xu, Gang and
             Wang, Zhifang and Wu, Huifeng and Liu, Yong},
  title   = {{FLARE}: Fast Large-Scale Autonomous Exploration Guided by
             Unknown Regions},
  journal = {IEEE Robotics and Automation Letters},
  volume  = {10},
  number  = {11},
  pages   = {12197--12204},
  year    = {2025},
  doi     = {10.1109/LRA.2025.3620618}
}

@ARTICLE{cai2019inspect,
  author={Cai, Hong and Mostofi, Yasamin},
  journal={IEEE Transactions on Robotics}, 
  title={Human-Robot Collaborative Site Inspection Under Resource Constraints}, 
  year={2019},
  volume={35},
  number={1},
  pages={200-215},
  doi={10.1109/TRO.2018.2875389}}

@INPROCEEDINGS{2023escort,
  author={Fletcher, Lance G. and Perali, Priyankari and Beathard, Andrew and O'Kane, Jason M.},
  booktitle={IEEE/RSJ International Conference on Intelligent Robots and Systems (IROS)}, 
  title={A Visibility-Based Escort Problem}, 
  year={2023},
  volume={},
  number={},
  pages={4804-4811},
  doi={10.1109/IROS55552.2023.10341574}
  }

@article{saboia2022achord,
  title={{ACHORD}: Communication-aware multi-robot coordination with intermittent connectivity},
  author={Saboia, Maira and Clark, Lillian and Thangavelu, Vivek and Edlund, Jeffrey A and Otsu, Kyohei and Correa, Gustavo J and Varadharajan, Vivek Shankar and Santamaria-Navarro, Angel and Touma, Thomas and Bouman, Amanda and others},
  journal={IEEE Robotics and Automation Letters},
  volume={7},
  number={4},
  pages={10184--10191},
  year={2022},
  publisher={IEEE}
}

@inproceedings{gao2022meeting,
  title={Meeting-merging-mission: A multi-robot coordinate framework for large-scale communication-limited exploration},
  author={Gao, Yuman and Wang, Yingjian and Zhong, Xingguang and Yang, Tiankai and Wang, Mingyang and Xu, Zhixiong and Wang, Yongchao and Lin, Yi and Xu, Chao and Gao, Fei},
  booktitle={IEEE/RSJ International Conference on Intelligent Robots and Systems (IROS)},
  pages={13700--13707},
  year={2022},
}

@article{song2024rendezvous,
  title={Multi-Robot Rendezvous in Unknown Environment with Limited
  Communication},
  author={Song, Kun and Chen, Gaoming and Liu, Wenhang and Xiong, Zhenhua},
  journal={IEEE Robotics and Automation Letters},
  volume={9},
  number={11},
  pages={9478--9485},
  year={2024},
  doi={10.1109/LRA.2024.3460420},
  publisher={IEEE}
}

@inproceedings{ho_kim2024mapex,
  author    = {Ho, Cherie and Kim, Seungchan and Moon, Brady and
               Parandekar, Aditya and Harutyunyan, Narek and Wang, Chen and
               Sycara, Katia and Best, Graeme and Scherer, Sebastian},
  title     = {{MapEx}: Indoor Structure Exploration with Probabilistic
               Information Gain from Global Map Predictions},
  booktitle = {IEEE International Conference on Robotics and Automation
               (ICRA)},
  year      = {2025},
  pages     = {13074--13080}
}

@article{zhang2022mr,
  title={{MR-TopoMap}: Multi-robot exploration based on topological map in communication restricted environment},
  author={Zhang, Zhaoliang and Yu, Jincheng and Tang, Jiahao and Xu, Yuanfan and Wang, Yu},
  journal={IEEE Robotics and Automation Letters},
  volume={7},
  number={4},
  pages={10794--10801},
  year={2022},
  publisher={IEEE}
}

@inproceedings{silva2024communication,
  title={Communication-Constrained Multi-Robot Exploration with Intermittent Rendezvous},
  author={da Silva, Alysson Ribeiro and Chaimowicz, Luiz and Silva, Thales C. and Hsieh, M. Ani},
  booktitle={IEEE/RSJ International Conference on Intelligent Robots and Systems (IROS)},
  year={2024},
  pages={3490--3497},
  doi={10.1109/IROS58592.2024.10802343}
}

@article{hui2025pcexplorer,
  title={PC-Explorer: Decentralized Multi-UAV Exploration in
  Bandwidth-Limited Environments},
  author={Hui, Yulin and Chang, Guangju and Lu, Junjie and Zhang, Xuewei and
  Li, Zhiyu and Tian, Bailing},
  journal={IEEE Robotics and Automation Letters},
  volume={10},
  number={9},
  pages={9200--9207},
  year={2025},
  doi={10.1109/LRA.2025.3592139},
  publisher={IEEE}
}

@misc{tian2026bodyguards,
  title={{BodyGuards}: Escorting by Multiple Robots in Unknown Environment
  under Limited Communication},
  author={Tian, Zhuoli and Bao, Yanze and Guo, Meng},
  howpublished={arXiv:2603.15108},
  year={2026},
  eprint={2603.15108},
  archivePrefix={arXiv},
  primaryClass={cs.RO},
  doi={10.48550/arXiv.2603.15108}
}

@INPROCEEDINGS{2021intention,
  author={Conte, Dean and Furukawa, Tomonari},
  booktitle={IEEE International Conference on Robotics and Automation (ICRA)}, 
  title={Autonomous Robotic Escort Incorporating Motion Prediction and Human Intention}, 
  year={2021},
  volume={},
  number={},
  pages={3480-3486},
  doi={10.1109/ICRA48506.2021.9561469}
  }

@article{tian2022kimera,
  title={Kimera-multi: Robust, distributed, dense metric-semantic slam for multi-robot systems},
  author={Tian, Yulun and Chang, Yun and Herrera Arias, Fernando and Nieto-Granda, Carlos and How, Jonathan P and Carlone, Luca},
  journal={IEEE Transactions on Robotics},
  volume={38},
  number={4},
  pages={2022--2038},
  year={2022},
  publisher={IEEE}
}

@inproceedings{moravec1985high,
  title={High resolution maps from wide angle sonar},
  author={Moravec, Hans and Elfes, Alberto},
  booktitle={IEEE International Conference on Robotics and Automation (ICRA)},
  volume={2},
  pages={116--121},
  year={1985},
}

@article{kim2026relay,
  title={{GP}-Driven Adaptive Tube {MPC} for Communication-Preserving Navigation of Mobile Relay Robots in Indoor Disaster Environments},
  author={Kim, Dongju and Kim, Sungjae and Suh, Jin-Ho},
  journal={Sensors},
  year={2026},
  volume={26},
  number={13},
  pages={3981},
  doi={10.3390/s26133981}
}

@article{wang2025messenger,
  title={Online Path Planning of Messenger {UAV} in Air--Ground Coordination Over Urban Areas},
  author={Wang, Yuyang and Xin, Bin and Ding, Yulong and He, Bin and Chen, Jie},
  journal={IEEE Transactions on Vehicular Technology},
  year={2025},
  volume={74},
  number={5},
  pages={7135--7151},
  doi={10.1109/TVT.2024.3522884}
}

@inproceedings{tian2024ihero,
  author={Tian, Zhuoli and Zhang, Yuyang and Wei, Jinsheng and Guo, Meng},
  title={{iHERO}: Interactive Human-oriented Exploration and Supervision Under Scarce Communication},
  booktitle={Proceedings of Robotics: Science and Systems},
  year={2024},
  address={Delft, Netherlands},
  month={July},
  doi={10.15607/RSS.2024.XX.115}
}

\end{document}